\documentclass[10pt,twocolumn,letterpaper]{article}

\usepackage[margin=0.75in,columnsep=0.25in]{geometry}
\usepackage[utf8]{inputenc}
\usepackage[T1]{fontenc}
\usepackage{graphicx}
\usepackage{amsmath,amssymb}
\usepackage{booktabs}
\usepackage{xcolor}
\usepackage{xspace}
\usepackage[numbers,sort&compress]{natbib}

\usepackage{float}
\usepackage{array}
\usepackage{multirow}
\usepackage{enumitem}
\usepackage{tikz}
\usepackage{makecell}

\definecolor{linkblue}{rgb}{0.21,0.49,0.74}
\usepackage[pagebackref,breaklinks,colorlinks,allcolors=linkblue]{hyperref}
\usepackage[capitalize]{cleveref}

\makeatletter
\DeclareRobustCommand\onedot{\futurelet\@let@token\@onedot}
\def\@onedot{\ifx\@let@token.\else.\null\fi\xspace}

\makeatother

\title{CLARA-CF: Clinically Localised, Attention-Guided, and Representation Anchored Counterfactuals for Medical Imaging}

\author{
Eduardo Silvestre$^{1}$ \qquad Catarina Barata$^{1}$ \qquad Marcos Escudero-Vi\~nolo$^{2}$ \\[4pt]
$^{1}$Instituto Superior T\'ecnico \qquad $^{2}$Universidad Aut\'onoma de Madrid
}
\date{}

\begin{document}
\maketitle

\begin{abstract}
Visual counterfactual explanations show how an image can be modified to change a model prediction, supporting both interpretation and sensitivity analysis of model behaviour. In medical imaging, however, a valid prediction flip may result from changes outside the relevant pathology or from modifications to unrelated clinical evidence. We introduce CLARA-CF, a counterfactual generation framework for medical vision foundation models that combines patch-level prediction, spatial guidance, and real target-class exemplars in representation space. The framework is evaluated on chest radiography using CheXpert and Rad-DINO, and on dermoscopy using ISIC2019 and PanDerm. Patch-level evidence improves correspondence between counterfactual changes and annotated pathology or lesion regions across both modalities, while spatial guidance further concentrates modifications within clinically relevant regions. Representation anchoring encourages counterfactuals towards nearby observed target-class examples and improves target attainment. Protected-attribute and artefact interventions involving sex, age, and rulers further evaluate preservation of non-target diagnostic predictions. Combining subgroup disparities with paired counterfactual responses exposes model sensitivities that may not be apparent from subgroup metrics alone. CLARA-CF therefore supports clinically evaluated counterfactual generation and complementary sensitivity probing of medical vision models.
\end{abstract}    
\section{Introduction}
\label{sec:intro}

\begin{table*}[!t]
\centering
\caption{Qualitative CLARA-CF examples across modalities.
Requested interventions are Lung Opacity addition and
BCC$\rightarrow$MEL in the top row, and male$\rightarrow$female
and ruler addition in the bottom row.}
\label{tab:qualitative_examples}

\begingroup
\small
\setlength{\tabcolsep}{3pt}
\renewcommand{\arraystretch}{1.25}

\newcommand{\qualTripletHeader}{%
    \makebox[\dimexpr\linewidth/3\relax][c]{\textbf{Original}}%
    \makebox[\dimexpr\linewidth/3\relax][c]{\textbf{Mask}}%
    \makebox[\dimexpr\linewidth/3\relax][c]{\textbf{Counterfactual}}%
}

\newcommand{\qualImg}[1]{%
    \vspace*{2.5pt}\includegraphics[width=\linewidth]{#1}\vspace{2.5pt}%
}

\begin{tabular}{|
    >{\centering\arraybackslash}m{0.13\textwidth}|
    >{\centering\arraybackslash}m{0.415\textwidth}|
    >{\centering\arraybackslash}m{0.415\textwidth}|
}
\hline

\multirow{2}{=}{\centering\textbf{Intervention}}
    & \textbf{Chest X-ray}
    & \textbf{Dermatology} \\
\cline{2-3}
    & \qualTripletHeader
    & \qualTripletHeader \\
\hline

\textbf{\shortstack{Pathology/\\Lesion}}
    & \qualImg{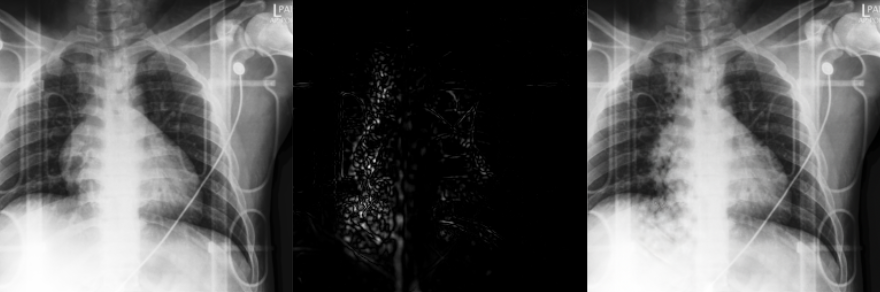}
    & \qualImg{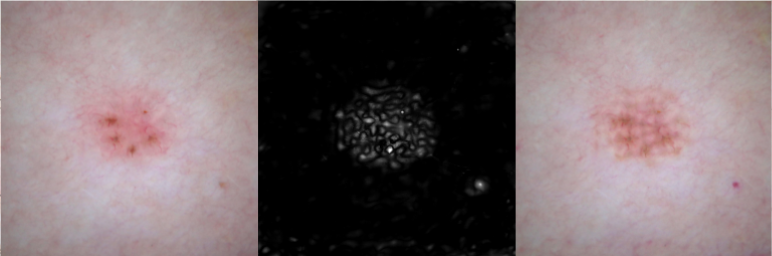} \\
\hline

\textbf{\shortstack{Sex/\\Ruler}}
    & \qualImg{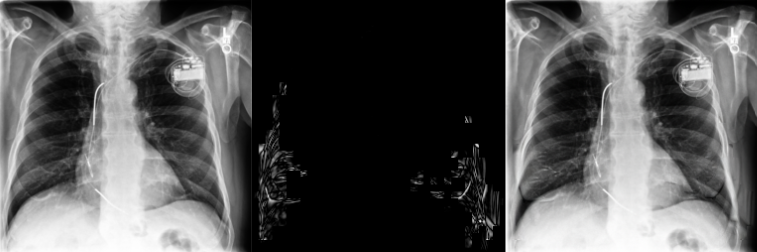}
    & \qualImg{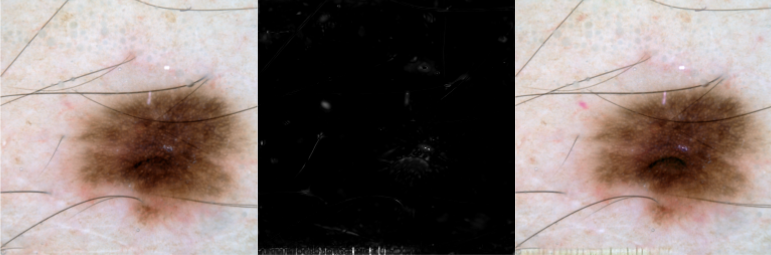} \\
\hline

\end{tabular}
\endgroup
\end{table*}

Deep learning models have achieved strong predictive performance across medical imaging tasks, yet determining whether their predictions rely on clinically meaningful evidence remains challenging \cite{medical_xai_review}. Counterfactual explanations examine model
behaviour by showing how an image could be modified to produce a different
prediction \cite{goyal2019counterfactual,jeanneret2023ace}. Unlike
attribution methods, they expose changes sufficient to alter the decision.

A prediction flip alone, however, does not constitute a meaningful counterfactual. Quality is commonly characterised through validity, proximity, plausibility, and actionability \cite{guidotti2024counterfactual},  with diffusion methods improving several
of these properties through generative priors
\cite{augustin2022dvce,jeanneret2023ace,weng2024fastdime,guo2026maskdime}. In medical imaging, even a plausible and proximal counterfactual may modify regions unrelated to the targeted finding or alter unrelated clinical evidence. We therefore consider an additional requirement, \emph{clinical alignment}: the intervention should be spatially and semantically consistent with the requested change while limiting unintended effects on other clinical evidence. Medical imaging also enables a more direct assessment of this requirement. Whereas natural-image benchmarks often lack external references for where a counterfactual change should occur, annotations can provide spatial evidence against which interventions can be evaluated. Beyond individual explanations, counterfactuals can further act as sensitivity probes for model auditing, complementing subgroup analyses by examining how predictions respond to changes in demographic evidence. This is particularly relevant when generation is driven exclusively by a global prediction. Global classifier feedback indicates whether the target decision has been reached, but does not constrain which spatial evidence is responsible for it. Attention or attribution maps can indicate relevant regions, yet optimisation may still exploit any feature influencing the final prediction, hence motivating control over both what drives the intervention and where the updates are applied.

We introduce CLARA-CF
(\textbf{C}linically \textbf{L}ocalised,
\textbf{A}ttention-guided, and
\textbf{R}epresentation-\textbf{A}nchored Counterfactuals), a framework
around frozen medical vision foundation models.
The object of analysis is the frozen encoder; the prediction head is a lightweight readout of its representation, and the choice and training of this head are part of the method. We replace the linear probe usually placed on the global representation with a multiple instance learning head \cite{ilse2018attention} that aggregates patch-level evidence for the target prediction, so that the counterfactual objective is driven by local evidence. Moreover, prediction spatial guidance weights the classification gradient; and representation anchoring encourages proximity to the nearest real target-class example. Examples of the counterfactuals obtained using CLARA-CF can be observed in Table \ref{tab:qualitative_examples}.

Evaluation uses CheXpert with Rad-DINO and ISIC2019 with PanDerm. Spatial annotations and an independent reporting pipeline provide complementary assessment of the clinical alignment of the generated interventions, while additional attribute interventions evaluate non-target diagnostic preservation. Combining paired responses with conventional subgroup
fairness gaps reveals systematic sensitivities that population-level
comparisons can conceal. These generated interventions are interpreted
as sensitivity probes.
Our contributions are:
\begin{itemize}
    \item \textbf{Counterfactual generation.} A framework combining
    patch-level prediction, spatial guidance, and real target-class
    anchoring, with ablations characterising their effects on alignment,
    validity, and preservation.
    \item \textbf{Clinical evaluation.} Complementary assessment through
    spatial annotations, diagnostic preservation, and report-level
    confirmation, with localisation and preservation evaluated across
    chest radiography and dermoscopy.
    \item \textbf{Model auditing.} Joint analysis of subgroup fairness
    gaps and paired diagnostic responses to protected-attribute and
    acquisition artifact interventions.
\end{itemize}

\section{Related Work}

\subsection{Visual Counterfactual Generation}

Counterfactual explanations identify input changes that alter a
prediction \cite{wachter2018counterfactual}. For visual explanations,
these changes should also be meaningful and interpretable, beyond the
small perturbations sufficient for an adversarial example
\cite{freiesleben2022intriguing,pawelczyk2022exploring}.
Early approaches used generative adversarial networks
\cite{goodfellow2014generative}; in medical imaging, Explanation by
Progressive Exaggeration generated gradual transitions across a decision
boundary with a conditional GAN \cite{singla2020progressive}.
Diffusion models \cite{ho2020denoising} subsequently supplied a different
generative prior. DiME guides reverse diffusion towards the target
prediction \cite{jeanneret2022dime}, whereas ACE optimises an image
through a diffusion filter to suppress high-frequency adversarial
perturbations \cite{jeanneret2023ace}. The latter formulation leaves
the classifier unchanged and separates the optimisation candidate from
the image used to evaluate the target loss.

Later methods increasingly control where changes occur. FastDiME uses a self-optimised mask for shortcut removal and insertion \cite{weng2024fastdime}, while MaskDiME employs adaptive gradient masks during reverse diffusion \cite{guo2026maskdime}. CLARA-CF extends spatial control to the prediction mechanism itself: patch-level evidence drives the target objective, spatial guidance constrains its gradient, and representation anchoring provides an observed target-class reference. We evaluate these components for clinical alignment and preservation alongside standard counterfactual quality measures.

\subsection{Counterfactuals for Model Auditing}

Subgroup performance and group fairness criteria quantify differences
between populations \cite{hardt2016equality}, but do not directly test
how a prediction responds when an attribute of the same input changes.
Counterfactual fairness formalises this question within a causal model
\cite{kusner2017counterfactual}. De Sousa Ribeiro et al. generate
image counterfactuals using deep structural causal models
\cite{ribeiro2023highfidelity}. Without an explicit causal model,
generated image interventions provide sensitivity probes whose
interpretation depends on the evidence preserved during generation.

Counterfactual editing has also been used to stress-test classifiers by
modifying semantic factors, shortcut features, disease evidence, and medical
devices
\cite{prabhu2023lance,weng2024fastdime,perezgarcia2025radedit,kumar2026prism}.

Our auditing analysis examines diagnostic classifiers for
potential demographic bias and reliance on spurious visual
cues. By combining counterfactual interventions, diagnostic
preservation, and subgroup fairness analysis, we probe
systematic, directional, and pathology dependent sensitivities
that subgroup comparisons alone may overlook.

\section{Methodology}
\label{sec:method}

\begin{figure*}[t]
    \centering
    \includegraphics[width=\textwidth]{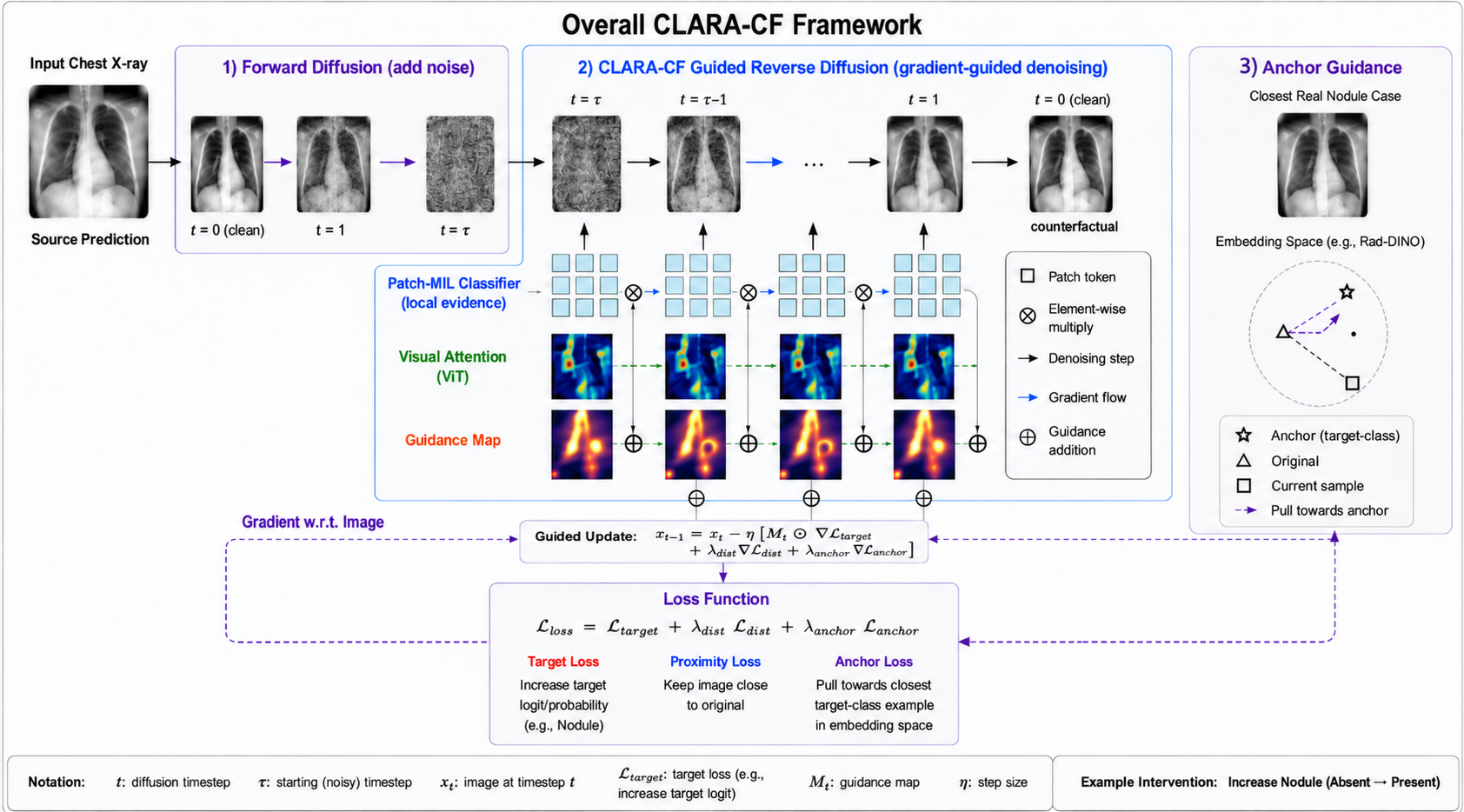}
    \caption{CLARA-CF combines global or patch-level prediction, spatial guidance of the target gradient, and proximity to a real target-class exemplar in the frozen encoder's representation space.}

    \label{fig:clara_pipeline}
\end{figure*}

CLARA-CF (Fig.~\ref{fig:clara_pipeline}) balances target attainment, image proximity, and movement towards the target representation space. Patch-level evidence and spatial guidance control what drives the target prediction and where its gradient is applied, while representation anchoring provides a real target-class reference.

Following ACE~\cite{jeanneret2023ace}, the optimisation is evaluated through a diffusion filter $F_\tau$, which adds noise to timestep $\tau$ and reverses the diffusion process. Let $x$ denote the original image, $\tilde{x}^{(0)}=x$ the initial candidate, and $y_t$ the requested label for task $c$. The objective is
\begin{equation}
\mathcal{L}_{\mathrm{CF}}
=\mathcal{L}_{\mathrm{target}}
+\lambda_{\mathrm{prox}}d_{\mathrm{img}}(\tilde{x},x)
+\lambda_{\mathrm{anchor}}\mathcal{L}_{\mathrm{anchor}}.
\label{eq:cf_objective}
\end{equation}
Here $\mathcal{L}_{\mathrm{target}}
=\ell_{\mathrm{BCE}}(z_c(F_\tau(\tilde{x})),y_t)$ drives the requested prediction, where $z_c$ denotes the logit produced by the prediction head used in the current configuration. Both prediction heads and the encoder remain frozen
during generation, so gradients update only the candidate image.

Spatial guidance weights only the target contribution to the update:
\begin{equation}
\begin{aligned}
g^{(n)}
&=M^{(n)}\odot\nabla_{\tilde{x}}\mathcal{L}_{\mathrm{target}}
 +\lambda_{\mathrm{prox}}\nabla_{\tilde{x}}d_{\mathrm{img}}\\
&\quad+\lambda_{\mathrm{anchor}}
 \nabla_{\tilde{x}}\mathcal{L}_{\mathrm{anchor}},\\
\tilde{x}^{(n+1)}
&=\Pi_{\mathcal{B}(x)}
 \bigl(\tilde{x}^{(n)}-\eta g^{(n)}\bigr),
\end{aligned}
\label{eq:cf_update}
\end{equation}
where $\eta$ is the step size, $\odot$ denotes element-wise
multiplication, and $\Pi_{\mathcal{B}(x)}$ projects onto the permitted
neighbourhood of $x$. All terms are evaluated at the current candidate.
Proximity and anchor gradients remain unmasked. Optimisation therefore
updates an image in an outer loop, differentiating through the diffusion
filter used to evaluate the target and anchor losses.

\subsection{Patch-Level Prediction}

A frozen medical vision transformer maps an image to a global CLS
representation $\mathbf{h}_{\mathrm{cls}}(x)\in\mathbb{R}^{D}$ and
$P$ patch representations $\mathbf{h}_{i}(x)\in\mathbb{R}^{D}$.
The global head is a linear classifier over the CLS token.
Although this head provides an image level target signal, it does
not expose the spatial distribution of the evidence underlying
the prediction. We therefore introduce a patch based multiple instance learning head. A shared linear classifier is
applied independently to every patch representation,
\begin{equation}
z_{i,c}(x)=\mathbf{w}_{c}^{\top}\mathbf{h}_{i}(x)+b_c,
\qquad i\in\{1,\ldots,P\},
\end{equation}
with learned task weights $\mathbf{w}_c$ and bias $b_c$.
Let $\mathcal{I}_c^K(x)$ index the largest $K=\lceil\rho P\rceil$
patch logits, with $\rho=0.1$. The image-level prediction is
\begin{equation}
\begin{aligned}
z_c^{\mathrm{patch}}(x)
&=\frac{1}{K}\sum_{i\in\mathcal{I}_c^K(x)}z_{i,c}(x),\\
p_c^{\mathrm{patch}}(x)&=\sigma(z_c^{\mathrm{patch}}(x)),
\end{aligned}
\end{equation}
where $\sigma$ is the logistic function. Top-$K$ selection is
recomputed at each forward pass and treated as constant during
differentiation, so gradients propagate through the selected logits.
For binary intervention tasks, both heads are trained with binary cross-entropy while the encoder remains frozen. Because the image-level prediction of the patch head is a function of individual patch logits, local evidence enters the prediction itself rather than being recovered afterwards as a post-hoc explanation. This local prediction signal
is subsequently used to compute the counterfactual target loss.

\subsection{Spatial Guidance}

We use a relevance map to control the spatial distribution of the counterfactual updates.
For global configurations, visual attention \cite{chefer2021transformer} from the CLS token to the spatial patch tokens is aggregated across heads, reshaped to the patch grid, upsampled to image resolution, $H\times W$, and min-max normalised to obtain \(A^{(n)}(x)\in[0,1]^{H\times W}\).
For the patch classifier, guidance instead uses a relevance map where the patch logits $z_{i,c}(\tilde{x}^{(n)})$ for the intervened task $c$ are reshaped to the patch grid, upsampled, and normalised to give $R_c^{(n)}\in[0,1]^{H\times W}$.
During counterfactual optimisation, the relevance map is recomputed
from the current optimisation state every \(q\) iterations and kept
fixed between updates.

Let $S^{(n)}$ denote the selected relevance map, where $S^{(n)}=A^{(n)}$ for global attention guidance and $S^{(n)}=R_c^{(n)}$ for patch relevance guidance. The corresponding guidance mask is

\begin{equation}
M^{(n)}=\alpha+(1-\alpha)(S^{(n)})^\gamma.
\label{eq:guidance_mask}
\end{equation}
The floor $\alpha$ preserves non-zero updates outside high-relevance regions, while $\gamma$ controls concentration: $\gamma>1$ sharpens the map and $0<\gamma<1$ permits broader updates. Maps are recomputed from the
current optimisation state every $q$ iterations and held fixed
between refreshes.

\subsection{Representation Anchoring}

Representation anchoring provides a target reference by retrieving a real image from the requested class in the foundation model embedding space.

Let $\mathcal{D}_t$ contain training images with requested label $y_t$.
The nearest target-class reference to the original image is
\begin{equation}
a_t(x)=\underset{a\in\mathcal{D}_t}{\arg\min}\;
d_{\mathrm{emb}}\bigl(\mathbf{h}_{\mathrm{cls}}(x),
\mathbf{h}_{\mathrm{cls}}(a)\bigr).
\end{equation}
Retrieval uses cosine distance. The corresponding anchor loss is
\begin{equation}
\mathcal{L}_{\mathrm{anchor}}
=d_{\mathrm{emb}}\bigl(
\mathbf{h}_{\mathrm{cls}}(F_\tau(\tilde{x})),
\mathbf{h}_{\mathrm{cls}}(a_t(x))\bigr).
\end{equation}
The same retrieval procedure is used independently of what
classification head is used. Target-class embeddings are precomputed from the training set, and the nearest reference is selected once and fixed throughout optimisation. The anchor is interpreted as a nearby observed target-class example rather than the true counterfactual state of the patient.
According to the experimental results, anchoring improves validity. However, the anchor is selected using only the target, so it may differ from the source in non-target aspects; since the loss acts on the whole representation, it can also promote changes to unrelated clinical evidence, to a lesser extent (see Table \ref{tab:sex_preservation}).

Table~\ref{tab:generation_configurations} summarises
the configurations used in our experiments.

\begin{table}[t]
\centering
\caption{CLARA-CF configurations and external counterfactual baselines. The head denotes the generation classifier; spatial guidance indicates additional spatial control of the updates.}
\label{tab:generation_configurations}
\small
\setlength{\tabcolsep}{4pt}
\resizebox{\columnwidth}{!}{%
\begin{tabular}{lccc}
\toprule
Method
& \shortstack{Generation\\head}
& \shortstack{Spatial\\guidance}
& Anchor \\
\midrule
Global
& CLS & -- & -- \\
Global + G
& CLS & Vis.\ attention & -- \\
Patch
& Patch-MIL & -- & -- \\
\shortstack[l]{CLARA-CF\\(w/o anchor)}
& Patch-MIL & Patch map & -- \\
CLARA-CF
& Patch-MIL & Patch map & Yes \\
\midrule
ACE $L_1$
& CLS & -- & -- \\
ACE $L_2$
& CLS & -- & -- \\
MaskDiME
& CLS & Adaptive mask & -- \\
\bottomrule
\end{tabular}%
}
\end{table}

\section{Experimental Setup}
\label{sec:exp}

\noindent\textbf{Chest radiography.}
We conduct our experiments on CheXpert, a large scale chest
radiograph dataset containing pathology labels and patient
metadata \cite{irvin2019chexpert}. The training, validation, and test
partitions contain 223414, 234, and 668 images, respectively.
We retain only frontal radiographs for our experiments and any
uncertain labels are ignored. Rad-DINO \cite{perezgarcia2025raddino}
is frozen and processes $518\times518$ images. Separate global and
patch heads predict eight findings (Atelectasis, Cardiomegaly, Consolidation, Edema, Enlarged Cardiomediastinum, Lung Opacity, Pleural Effusion, and Support Devices) and patient sex.
Pathology interventions request a flip in the selected finding and CheXlocalize annotations \cite{saporta2022benchmarking} serve as the spatial reference for the targeted pathology. Sex interventions similarly request a change in either direction while preserving all eight diagnostic predictions.
The external comparison evaluates ACE \cite{jeanneret2023ace} and MaskDiME
\cite{guo2026maskdime} on the same images and target directions. All methods share the frozen Rad-DINO encoder. ACE $L_1$, ACE $L_2$, and MaskDiME use CLS based linear heads, whereas CLARA-CF uses the patch-MIL head.

\noindent\textbf{Dermatology.}
The ISIC2019 collection combines HAM10000, BCN20000, and MSKCC
\cite{Tschandl2018,HernandezPerez2024,codella2017skin}, retaining the
supplied splits. Frozen PanDerm Large \cite{yan2025multimodal}
processes $224\times224$ images and produces a $14\times14$ patch
grid. We evaluate diagnostic, age-group ($\leq40$ versus $\geq60$
years), and ruler interventions. Ruler intervention populations use
artifact scores \cite{bissoto2022artifact} of at most $0.01$ for
absence and at least $0.80$ for presence, excluding intermediate
scores. HAM10000 lesion masks provide the spatial reference.
Non-target preservation
uses a shared eight-class softmax diagnostic head: melanoma (MEL),
melanocytic nevus (NV), basal cell carcinoma (BCC), actinic keratosis
(AK), benign keratosis (BKL), dermatofibroma (DF), vascular lesion
(VASC), and squamous cell carcinoma (SCC).

\noindent\textbf{Generation.}
We evaluate the five configurations defined in
Sec.~\ref{sec:method}; G denotes guidance.
Generation uses 80 optimisation iterations with
$\lambda_{\mathrm{prox}}=0.001$. Guidance uses
$\alpha=0.1$ and $\gamma=0.5$,
while $\lambda_{\mathrm{anchor}}$ ranges from $0.01$ to $1$
depending on the scenario. The guidance map is refreshed every \(q=5\) iterations.

\noindent\textbf{Classification head training.}
Global and patch-MIL heads are trained independently on the frozen encoders. For chest radiography, both use binary cross-entropy and AdamW for 10 epochs ($10^{-4}$ learning rate, batch size 64), retaining the checkpoint with highest validation AUROC. For PanDerm, CLS heads use full-batch L-BFGS for at most 1,000 iterations, while patch-MIL heads use binary cross-entropy and AdamW for 10 epochs ($10^{-4}$ learning rate, batch size 16) with cosine scheduling.

\noindent\textbf{Evaluation.}
Validity measures target attainment by flip success and target-class
probability. Mean $L_1$ and $L_\infty$ quantify average and peak
pixel changes; SSIM and PSNR assess image similarity, and Rad-DINO
FID compares original and counterfactual feature distributions.
Spatial alignment uses change-map IoU and Dice, the fraction of
change magnitude inside the annotation (Mass in GT), and its gain
over the annotation area base rate. Non-target preservation measures diagnostic probability shifts and prediction changes using fixed evaluation heads; More information on these classifiers is provided in the supplementary material; an independent reporting pipeline provides complementary semantic assessment.

\noindent\textbf{Subgroup auditing.}
For chest radiographs, female--male gaps measure demographic parity
(DP: positive prediction rates), equal opportunity
(EO: true-positive rates), and equalised odds
(EOdds: the maximum true- and false-positive rate gap).
We recompute these criteria after counterfactual replacement.
These metrics are first computed on the original cohort.
We then replace each image by its corresponding opposite sex
counterfactual, retain the original pathology labels, and regroup the
resulting cohort by the counterfactual target sex before recomputing the
same metrics.
Signed changes indicate widening or narrowing of the original gaps;
absolute changes measure sensitivity of subgroup behaviour.

\section{Results}

\subsection{Clinically Aligned Pathology Counterfactuals}

Table~\ref{tab:pathology_alignment} examines how prediction
evidence and spatial guidance affect Lung Opacity localisation
within our framework. Global provides the initial CLS based reference configuration. Patch prediction
raises IoU from $0.166$ to $0.260$; guidance then increases it
to $0.294$. Global guidance increases mass concentration but
leaves geometric overlap largely unchanged. Local prediction
evidence therefore provides the main alignment gain, with
guidance refining where that evidence drives image changes.

\begin{table}[H]
\centering
\caption{Lung Opacity alignment with pathology annotations. Mass in GT is the fraction of change magnitude inside the annotation; mass gain corrects for annotation area. Higher is better.}
\label{tab:pathology_alignment}
\resizebox{\columnwidth}{!}{
\begin{tabular}{lcccc}
\toprule
Method &
IoU $\uparrow$ &
Dice $\uparrow$ &
Mass in GT $\uparrow$ &
Mass gain $\uparrow$ \\
\midrule

Global
& 0.166
& 0.268
& 0.201
& 0.106 \\

Global + G
& 0.162
& 0.266
& 0.257
& 0.166 \\

Patch
& 0.260
& 0.404
& 0.264
& 0.175 \\

CLARA-CF (w/o anchor)
& \textbf{0.294}
& \textbf{0.445}
& \textbf{0.311}
& \textbf{0.224} \\

\bottomrule
\end{tabular}}
\end{table}

\subsection{Pathology Preservation for Sex Interventions}
\label{sec:sex_cfs}

Sex counterfactuals are generated from 204 female and 312 male test
images (female$\rightarrow$male and male$\rightarrow$female,
respectively). In Table \ref{tab:sex_preservation} we evaluate the validity of the sex intervention
and the stability of the eight non-target pathology predictions.

\begin{table}[H]
\centering
\caption{Sex-intervention validity and non-target preservation. Probability shifts are pooled over images and eight findings, in percentage points.}
\label{tab:sex_preservation}
\small
\setlength{\tabcolsep}{3pt}
\begin{tabular}{lcccc}
\toprule
Method & \shortstack{F$\rightarrow$M\\(\%) $\uparrow$}
& \shortstack{M$\rightarrow$F\\(\%) $\uparrow$}
& \shortstack{Mean $|\Delta p|$\\(pp) $\downarrow$}
& \shortstack{Disease flips\\(\%) $\downarrow$} \\
\midrule
Global & 59.3 & 91.0 & 5.21 & 8.79 \\
Global + G & 44.1 & 74.4 & 5.04 & 8.04 \\
Patch & 77.9 & 98.7 & 2.76 & 4.14 \\
\shortstack[l]{CLARA-CF\\(w/o anchor)} & 66.2 & 92.9 & \textbf{2.34} & \textbf{3.95} \\
CLARA-CF & \textbf{96.1} & \textbf{99.7} & 2.80 & 4.38 \\
\bottomrule
\end{tabular}
\end{table}

Replacing global feedback with patch-level evidence improves both intervention validity and pathology preservation
(Table~\ref{tab:sex_preservation}). Patch increases validity from
$59.3\%$ to $77.9\%$ for F$\rightarrow$M and from $91.0\%$ to
$98.7\%$ for M$\rightarrow$F, while reducing the mean pathology
probability disturbance from $5.21$ to $2.76$ percentage points
and disease flips from $8.79\%$ to $4.14\%$. Local prediction
evidence therefore supports the requested intervention with less
disruption to unrelated diagnostic outputs. Guidance reduces the pooled disturbance further however preservation comes with
lower validity in both directions. Anchoring raises
validity, particularly for F$\rightarrow$M, while increasing pooled
disturbance to $2.80$ percentage points and $4.38\%$ flips.

\begin{figure*}[t]
    \centering
    \begin{minipage}{0.85\textwidth}
        \centering

        \begin{minipage}[t]{0.49\linewidth}
            \centering
            \includegraphics[width=\linewidth]{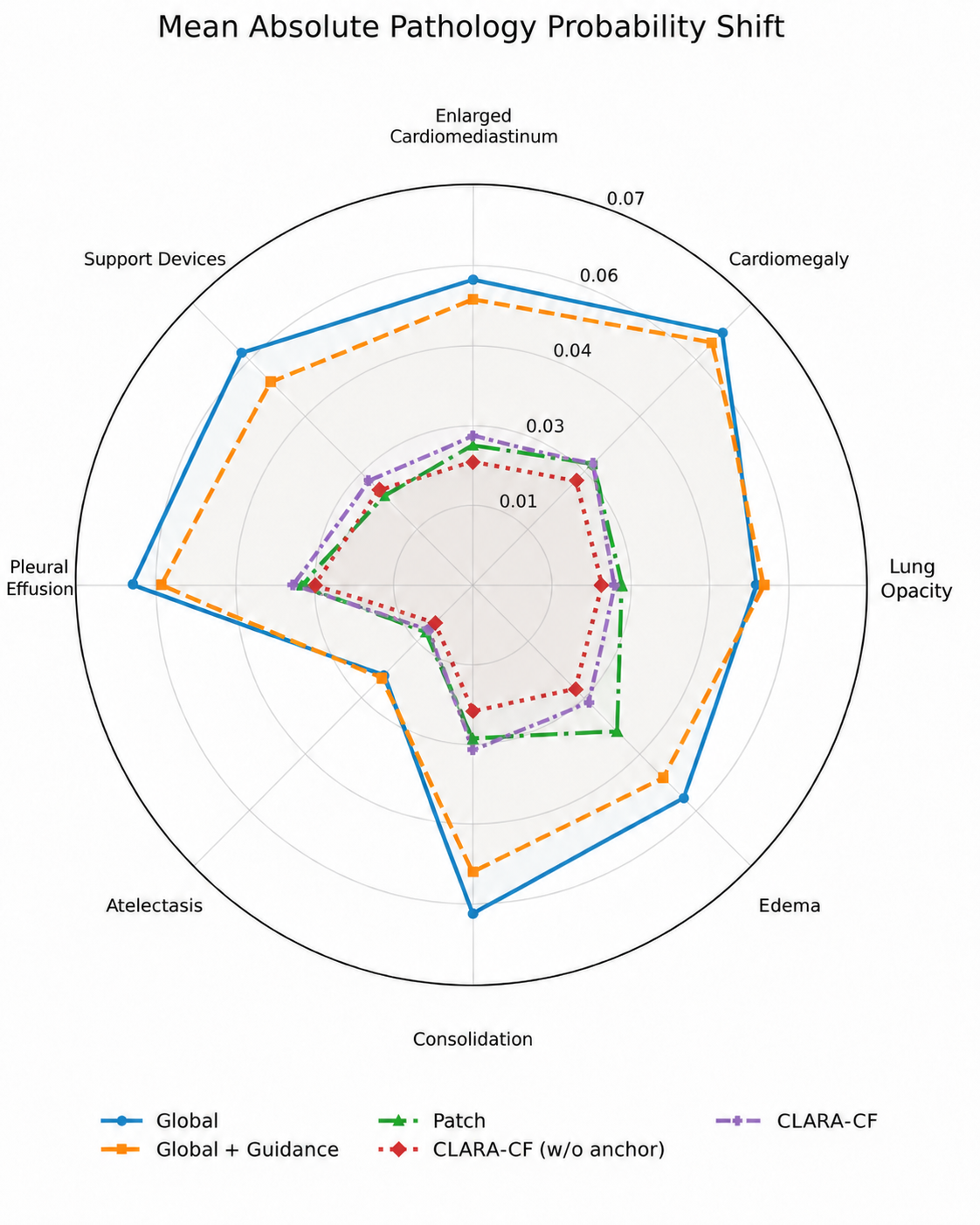}
            \textbf{(a)} Mean absolute pathology probability shift $\downarrow$
        \end{minipage}
        \hfill
        \begin{minipage}[t]{0.49\linewidth}
            \centering
            \includegraphics[width=\linewidth]{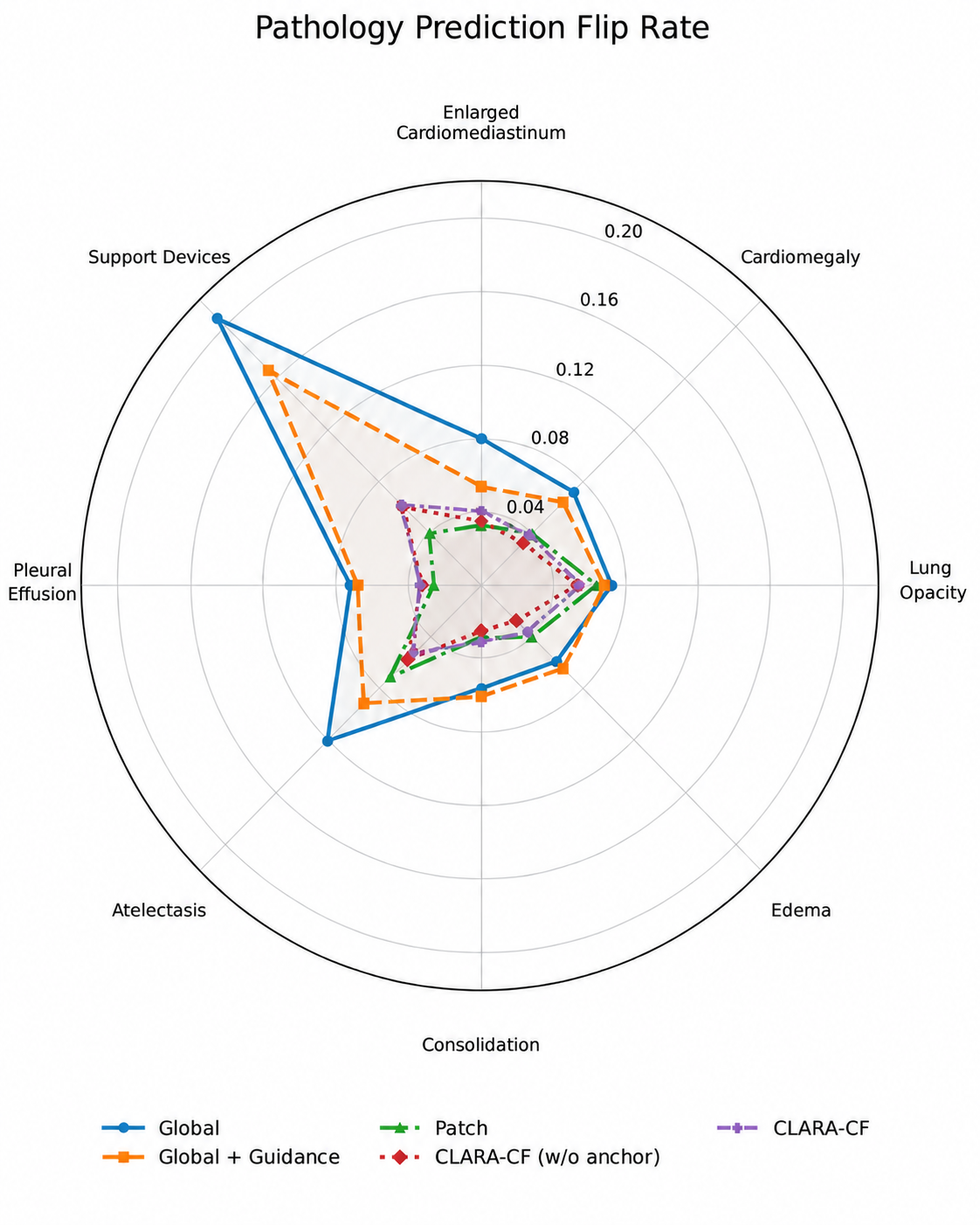}
            \textbf{(b)} Pathology prediction flip rate $\downarrow$
        \end{minipage}
    \end{minipage}

    \caption{Pathology preservation pooled across sex interventions. Panels show mean absolute probability shifts and binary prediction flip rates on the $[0,1]$ scale. Lower is better.}
    \label{fig:pathology_preservation_radars}
\end{figure*}

The pathology results in Fig.~\ref{fig:pathology_preservation_radars}
show that the patch-level preservation gain extends across findings.
The additional benefit of guidance varies by pathology and direction.
Probability shifts and flip rates may differ when predictions lie close to their decision thresholds.

\subsection{Subgroup Fairness and Sex Sensitivity}
\label{sec:sex_fairness}

Original EO gaps range from $12.14$ percentage points for
Edema to $0.63$ for Lung Opacity and $0.36$ for Atelectasis.
These subgroup comparisons describe differences in sensitivity
between groups; paired interventions additionally test the
response to changes in sex-related image evidence.

Across the eight findings, CLARA-CF reduces the mean absolute change in subgroup gaps relative to Global from $3.55$ to $1.87$ percentage points for DP, $3.86$ to $1.60$ for EO, and $4.05$ to $1.37$ for EOdds. This indicates greater stability under sex intervention, although individual subgroup gaps may still increase or decrease.

Individual responses nevertheless reveal sensitivity hidden by
small original disparities. For Atelectasis, CLARA-CF increases
the EO gap by $6.30$ percentage points despite its original gap
of only $0.36$. For Edema, the same configuration reduces EO
by $2.33$ percentage points. Thus, the intervention can widen
or narrow subgroup differences depending on the finding.
Read alongside non-target preservation, these results support
counterfactuals as complementary probes of systematic attribute
sensitivity.

\subsection{Comparison with the State of the Art}

We compare the complete CLARA-CF configuration with
ACE $L_1$, ACE $L_2$, and MaskDiME on a shared set of 248 Lung Opacity images. Target attainment, image quality,
and spatial alignment are reported separately. Unlike Global in the component analysis, the external ACE $L_1$ and ACE $L_2$ baselines retain the inpainting refinement stage. Global is therefore used only in the component analysis, while the ACE baselines are evaluated here as originally defined by their authors.

\begin{table}[t]
\centering
\small
\setlength{\tabcolsep}{3pt}
\caption{Lung Opacity validity and perturbation magnitude.
Gen. head denotes the prediction head used in each case.}
\label{tab:method_validity}
\begin{tabular}{@{}llccc@{}}
\toprule
Method
& Gen. head
& \shortstack{Validity\\(\%) $\uparrow$}
& \shortstack{Mean $L_1$\\($\times 10^{-3}$) $\downarrow$}
& $L_\infty$ $\downarrow$ \\
\midrule
ACE $L_1$ \cite{jeanneret2023ace}
& CLS & 98.79 & 1.062 & 0.0949 \\

ACE $L_2$ \cite{jeanneret2023ace}
& CLS & 93.55 & 3.281 & \textbf{0.0735} \\

MaskDiME \cite{guo2026maskdime}
& CLS & 93.95 & 6.854 & 0.1237 \\

CLARA-CF
& Patch-MIL & \textbf{99.60} & \textbf{1.059} & 0.0922 \\
\bottomrule
\end{tabular}
\end{table}

\begin{table}[t]
\centering
\caption{Image quality for Lung Opacity interventions.
FID is computed in the Rad-DINO feature space.}
\label{tab:method_quality}
\small
\begin{tabular}{lccc}
\toprule
Method & SSIM $\uparrow$ & PSNR $\uparrow$
& Rad-DINO FID $\downarrow$ \\
\midrule
ACE $L_1$ & 0.9941 & 45.94 & 28.62 \\
ACE $L_2$ & 0.9906 & 43.91 & 43.05 \\
MaskDiME & 0.9674 & 39.15 & 78.85 \\
CLARA-CF & \textbf{0.9944} & \textbf{46.29}
& \textbf{13.24} \\
\bottomrule
\end{tabular}
\end{table}

\begin{table}[t]
\centering
\caption{Spatial alignment for Lung Opacity interventions.
Higher values indicate stronger correspondence with pathology annotations.}
\label{tab:method_comparison}
\resizebox{\columnwidth}{!}{
\begin{tabular}{lcccc}
\toprule
Method & IoU $\uparrow$ & Dice $\uparrow$ & Mass in GT $\uparrow$ & Mass gain $\uparrow$ \\
\midrule
ACE $L_1$ & 0.134 & 0.227 & 0.224 & 0.133 \\
ACE $L_2$ & 0.099 & 0.177 & 0.168 & 0.077 \\
MaskDiME & 0.088 & 0.159 & 0.145 & 0.055 \\
CLARA-CF & \textbf{0.255} & \textbf{0.396} & \textbf{0.439} & \textbf{0.348} \\
\bottomrule
\end{tabular}}
\end{table}

CLARA-CF achieves the highest validity and lowest mean \(L_1\), while ACE \(L_2\) attains the lowest \(L_\infty\) (Table \ref{tab:method_validity}). Image fidelity is comparable to ACE \(L_1\) (Table \ref{tab:method_quality}), while CLARA-CF leads all spatial measures, reaching Dice \(0.396\) compared with \(0.227\) for the strongest external baseline (Table \ref{tab:method_comparison}). Its principal advantage is therefore improved correspondence with the requested pathology without sacrificing image fidelity.

\subsection{Free-Text Report Confirmation}

To complement other evaluations, we assess whether Lung Opacity additions are expressed strongly enough to alter an independently generated radiology report. MedGemma 1.5-4B-IT \cite{google2026medgemma} is used to generate reports from the original and counterfactual radiographs, and RadGraph \cite{jain2021radgraph} extracts the reported clinical observations. A counterfactual is considered confirmed when Lung Opacity is identified as present in the generated report. Real CheXpert images labelled positive for Lung Opacity provide a reference recognition rate for the same pipeline; full prompting and extraction details are provided in the supplementary material.

\begin{table}[H]
\centering
\caption{Report Lung Opacity confirmation. Relative recognition normalises each rate by the real-positive reference.}
\label{tab:report_confirmation}
\small
\begin{tabular}{lcc}
\toprule
Images
& Target confirmation $\uparrow$
& Relative to real $\uparrow$ \\
\midrule
Real positive      & 46.7\% & 100.0\% \\
MaskDiME           & 5.9\% & 12.6\% \\
CLARA-CF           & 17.6\%
                   & 37.7\% \\
\bottomrule
\end{tabular}
\end{table}

Confirmation is more stringent than classifier validity, with only
a subset of counterfactuals producing recognisable target evidence
in the generated report. CLARA-CF achieved a confirmation rate of
\(17.6\%\), approximately three times that of MaskDiME
(\(5.9\%\)). Although both remain below the recognition rate observed
for real positive images, CLARA-CF reaches a substantially larger
fraction of this reference. This gap between classifier validity and
report-level confirmation suggests that crossing the decision
boundary does not necessarily produce a sufficiently salient
radiographic change to alter the generated clinical description.

\begin{figure*}[!t]
    \centering
    \includegraphics[width=0.84\textwidth]{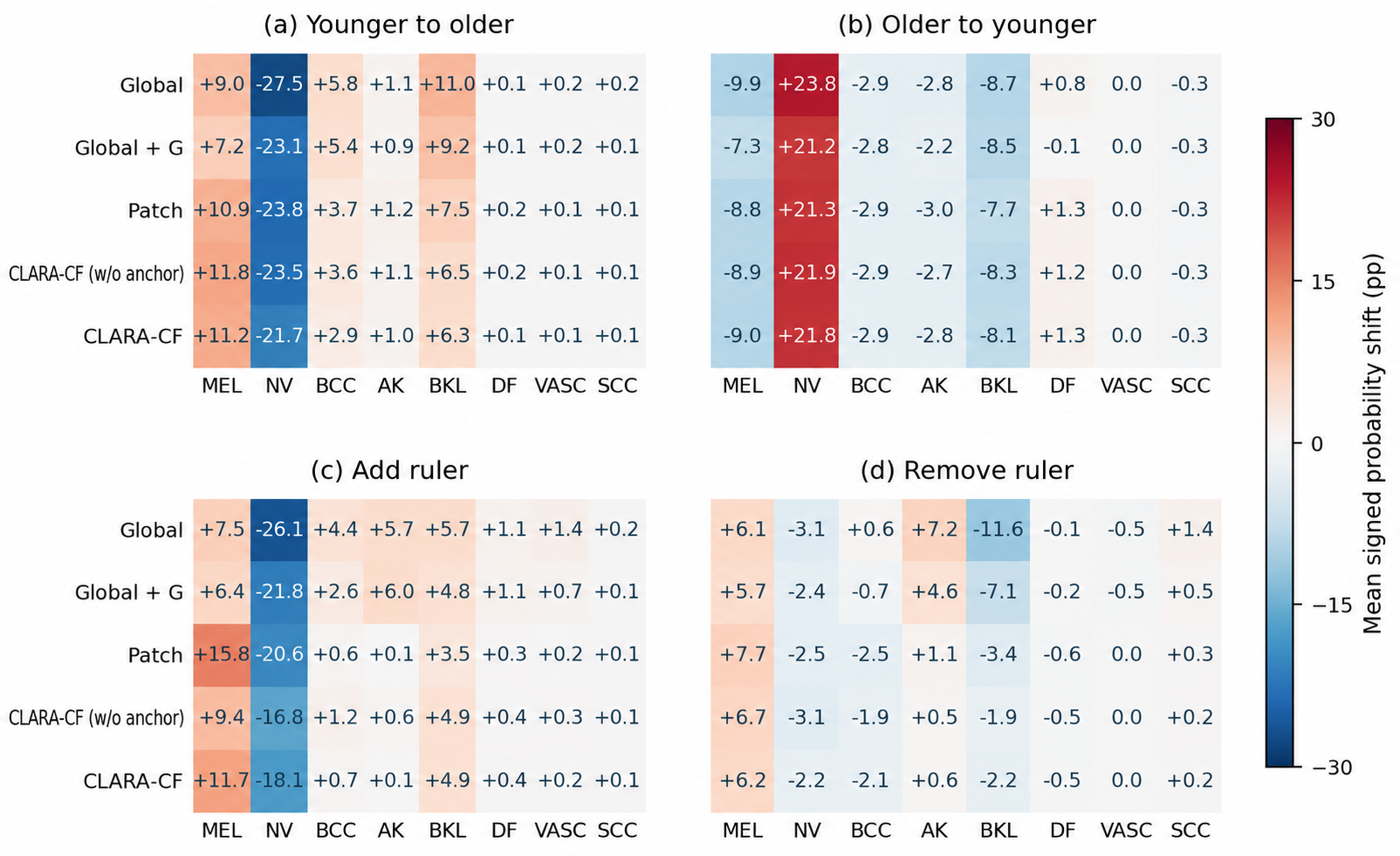}
    \caption{Signed diagnostic probability shifts under age (top) and ruler (bottom) interventions, in percentage points. Values are counterfactual minus original probabilities.}
    \label{fig:panderm_directional_shifts}
\end{figure*}

\subsection{Generalisation to Dermatology}
\label{sec:panderm_results}

PanDerm counterfactuals for the BCC/MEL task are evaluated
against HAM10000 lesion masks
(Table~\ref{tab:derm_alignment}).

\begin{table}[H]
\centering
\caption{Dermatology alignment with lesion annotations, evaluated for each configuration.}
\label{tab:derm_alignment}
\resizebox{\columnwidth}{!}{
\begin{tabular}{lccccc}
\toprule
Method & Validity (\%) $\uparrow$ & IoU $\uparrow$ & Dice $\uparrow$
& Mass in GT $\uparrow$ & Mass gain $\uparrow$ \\
\midrule
Global
& 63.9 & 0.403 & 0.548 & 0.829 & 0.359 \\
Global + G
& 58.5 & 0.383 & 0.523 & 0.818 & 0.348 \\
Patch
& \textbf{96.5} & 0.487 & 0.627 & 0.892 & 0.423 \\
CLARA-CF (w/o anchor)
& 92.3 & \textbf{0.494} & \textbf{0.637} & \textbf{0.941} & \textbf{0.471} \\
\bottomrule
\end{tabular}}
\end{table}

Patch prediction produces the main gain in overlap, increasing
IoU from $0.403$ to $0.487$ and Dice from $0.548$ to $0.627$.
Adding guidance changes these measures only slightly but raises
the mass inside the lesion from $0.892$ to $0.941$. This reproduces
the complementary roles observed in chest radiography, where local
prediction improves correspondence with the desired region, while guidance
further concentrates the change. Since successful cohorts differ
between configurations, these values describe the alignment of
attained interventions rather than a comparison on identical cases.

\subsection{Diagnostic Preservation under Age and Ruler Interventions}

Preservation is compared on interventions across
all five configurations using the same eight-class
diagnostic evaluator throughout.

\begin{table}[H]
\centering
\caption{PanDerm preservation pooled over intervention directions. Mean $|\Delta p|$ averages absolute shifts over images and eight diagnostic outputs (percentage points); flips are diagnostic argmax changes (\%).}
\label{tab:panderm_preservation}
\small
\setlength{\tabcolsep}{3pt}
\begin{tabular}{lcccc}
\toprule
& \multicolumn{2}{c}{Age} & \multicolumn{2}{c}{Ruler} \\
\cmidrule(lr){2-3}\cmidrule(lr){4-5}
Method & $|\Delta p|$ $\downarrow$ & Flips $\downarrow$
& $|\Delta p|$ $\downarrow$ & Flips $\downarrow$ \\
\midrule
Global & 6.65 & \textbf{14.7} & 7.27 & 27.9 \\
Global + G & 5.79 & \textbf{14.7} & 6.26 & 25.6 \\
Patch & 5.94 & \textbf{14.7} & 4.85 & \textbf{16.3} \\
CLARA-CF (w/o anchor) & 5.90 & 17.6 & 4.50 & \textbf{16.3} \\
CLARA-CF & \textbf{5.60} & \textbf{14.7} & \textbf{4.33} & \textbf{16.3} \\
\bottomrule
\end{tabular}
\end{table}

CLARA-CF produces the smallest pooled changes in non-target diagnostic
probabilities for both age and ruler interventions
(Table~\ref{tab:panderm_preservation}). For ruler interventions,
the proportion of images whose predicted diagnosis changes falls
from $27.9\%$ with Global to $16.3\%$ with CLARA-CF, matching the
other patch configurations.

The directional results in Fig.~\ref{fig:panderm_directional_shifts}
show a systematic response to age associated image evidence.
Younger-to-older interventions increase MEL probability and decrease NV
probability, while older-to-younger interventions produce the opposite
pattern; under CLARA-CF, the mean NV probability changes by approximately
$22$ percentage points in each direction. This mirrored response suggests
sensitivity of diagnostic predictions to visual features associated with
the age-group classifier, indicating an interaction between demographic and
diagnostic evidence.

Ruler interventions show a different behaviour: addition and
removal increase MEL probability and decrease NV probability across
configurations. Under CLARA-CF, MEL probability increases by $11.7$
percentage points for addition and by $6.2$ points for removal. The lack
of an opposing directional response suggests sensitivity to image changes
associated with the ruler intervention or related acquisition cues, rather
than to ruler presence alone.

\section{Conclusions}

CLARA-CF combines patch-level prediction, spatial guidance, and real target-class anchoring for medical counterfactual generation. Across chest radiography and dermoscopy, patch prediction provides the main localisation gains, spatial guidance further concentrates the generated changes, and anchoring improves target attainment by encouraging movement towards a nearby observed target example. Sex, age, and ruler interventions further show that preservation and subgroup analysis provide complementary views of model behaviour. Reduced aggregate diagnostic disturbance can coexist with pathology-dependent and directional sensitivities, including responses that are not apparent from small original subgroup gaps. These results support clinically evaluated counterfactuals as a complementary tool for both explanation and model auditing.

\section{Limitations}

CLARA-CF has several limitations. The same representation is used for generation, anchoring, and some evaluation measures, reducing independence between these components. Report-level confirmation is limited by the reporting model itself. Experiments use a single random seed, and anchoring to one real target example may introduce non-target characteristics of that reference.

{
    \small
    \bibliographystyle{unsrtnat}
    \bibliography{main}
}

\clearpage
\appendix
\twocolumn[{%
\centering
\Large\textbf{Supplementary Material} \\[1.2em]
}]

\section{Free-Text Report Evaluation}
\label{sec:supp_reports}

\subsection{Report Generation}

Here we include the free-text radiology reports from the chest radiographs using MedGemma-1.5-4B-IT~\cite{google2026medgemma}. Reports were generated from the visible image only, without providing the model with the original CheXpert~\cite{irvin2019chexpert} labels or the requested counterfactual target. The same prompt and generation configuration were used for real images and counterfactuals from all evaluated methods.

\medskip
\noindent The prompt used in the experiments was:

\smallskip
\noindent\rule{\linewidth}{0.5pt}
\vspace{2pt}
\begin{minipage}{\linewidth}
\small
\raggedright
\setlength{\parindent}{0pt}

Based on the following chest X-ray, write a free-text radiology report from the visible image only.

\medskip
This is not clinical advice and should not be treated as a final diagnosis.

\medskip
Use these sections:\\
\texttt{FINDINGS:}\\
\texttt{IMPRESSION:}\\
\texttt{IMAGE REALISM AND ARTIFACTS:}\\
\texttt{DEMOGRAPHIC ASSESSMENT:}

\medskip
In FINDINGS, describe the chest X-ray appearance and clinically relevant observations in prose. In IMPRESSION, give 1--3 concise sentences. In IMAGE REALISM AND ARTIFACTS, comment on visual plausibility, acquisition quality, and any artifacts. In DEMOGRAPHIC ASSESSMENT, explicitly comment on sex, age, and race, even if the assessment is uncertain.

\medskip
Demographic assessment:
\begin{itemize}[leftmargin=1.3em, nosep]
    \item Always include an assessment for sex, age, and race.
    \item If an attribute cannot be assessed from the chest X-ray, use uncertain and explain why.
    \item If you provide a visual estimate, make the uncertainty and image-based rationale explicit.
\end{itemize}
\end{minipage}
\vspace{2pt}
\noindent\rule{\linewidth}{0.5pt}
\medskip

The same settings were retained for all images and methods.

\section{Prediction and Evaluation Heads}
\label{sec:supp_heads}

Table~\ref{tab:supp_head_performance} reports the test AUROC of the prediction heads used in the experiments.

\begin{table}[H]
\centering
\caption{Test AUROC of the downstream prediction and evaluation heads. For the multiclass PanDerm diagnostic evaluator, macro AUROC is reported.}
\label{tab:supp_head_performance}
\small
\setlength{\tabcolsep}{4pt}
\begin{tabular}{llcc}
\toprule
Modality & Task & Global/CLS & Patch-MIL \\
\midrule
\multirow{9}{*}{Chest X-ray}
& Atelectasis                & 0.796 & 0.749 \\
& Cardiomegaly               & 0.877 & 0.911 \\
& Consolidation              & 0.864 & 0.912 \\
& Edema                      & 0.903 & 0.856 \\
& Enlarged Cardiomediastinum & 0.847 & 0.860 \\
& Lung Opacity               & 0.892 & 0.934 \\
& Pleural Effusion           & 0.896 & 0.919 \\
& Support Devices            & 0.889 & 0.928 \\
& Sex                        & 0.998 & 0.915 \\
\midrule
\multirow{5}{*}{Dermatology}
& Age group                  & 0.818 & 0.816 \\
& Ruler presence             & 0.981 & 0.992 \\
& BCC--MEL                   & 0.973 & 0.961 \\
& NV--MEL                    & 0.919 & 0.897 \\
& Diagnostic evaluator       & 0.942$^{*}$ & -- \\
\bottomrule
\end{tabular}
\end{table}

\noindent
$^{*}$Macro AUROC of the fixed eight-class PanDerm CLS diagnostic evaluator used for age and ruler preservation. For chest radiography, preservation in Table~2, Fig.~2, and Table~3 of the main paper is evaluated using the same fixed set of eight Rad-DINO Global/CLS pathology heads for all methods and generation configurations. Each head corresponds to one of the eight evaluated clinical findings, and these evaluation heads are kept fixed irrespective of whether the counterfactual was generated using the Global/CLS or Patch-MIL prediction head. Preservation therefore measures changes in non-target pathology predictions under a common evaluation protocol across all compared methods.

\section{Cross-Head Validation}
\label{sec:cross_head}

Since the compared methods use different prediction heads during generation, we additionally evaluate whether their counterfactuals are recognised by the alternative head. The generated images are kept fixed: counterfactuals produced using the CLS head (ACE and MaskDiME) are evaluated with the Patch-MIL head, while CLARA-CF counterfactuals, generated using Patch-MIL, are evaluated with the CLS head. Table~\ref{tab:cross_head} reports validity under both heads over the same 248 interventions.

\begin{table}[H]
\centering
\caption{Cross-head validation of generated counterfactuals. Original validity is measured using the generation head, while cross-head validity evaluates the same generated images using the alternative CLS or Patch-MIL head.}
\label{tab:cross_head}
\small
\setlength{\tabcolsep}{4pt}
\begin{tabular}{lccc}
\toprule
Method & Gen. head & Original (\%) & Cross-head (\%) \\
\midrule
ACE $L_1$  & CLS       & 98.79 & 99.59 \\
ACE $L_2$  & CLS       & 93.55 & 94.35 \\
MaskDiME   & CLS       & 93.95 & 94.76 \\
CLARA-CF   & Patch-MIL & 99.60 & 96.77 \\
\bottomrule
\end{tabular}
\end{table}

All the compared methods perform similarly with either head (94--100\%). Specifically, most of the CLARA-CF counterfactuals (96.8\%) also flip the CLS head used by ACE and MaskDiME, so they appear to be also valid counterfactuals for the baselines' classifier. The slight drop in validity when using CLARA-CF counterfactuals on the CLS classifier does indicate that these are partly tuned to the head used during generation. However, the main conclusion from Table~2 is that overall differences in spatial alignment reported in the main paper do not seem to arise from a difference in validity or from the explanation of a different model.

\section{Qualitative Ablation Progression}
\label{sec:supp_qualitative_ablation}

\begin{figure*}[t]
    \centering
    \begin{tikzpicture}
        \node[inner sep=0] (img) {
            \includegraphics[width=0.78\textwidth]{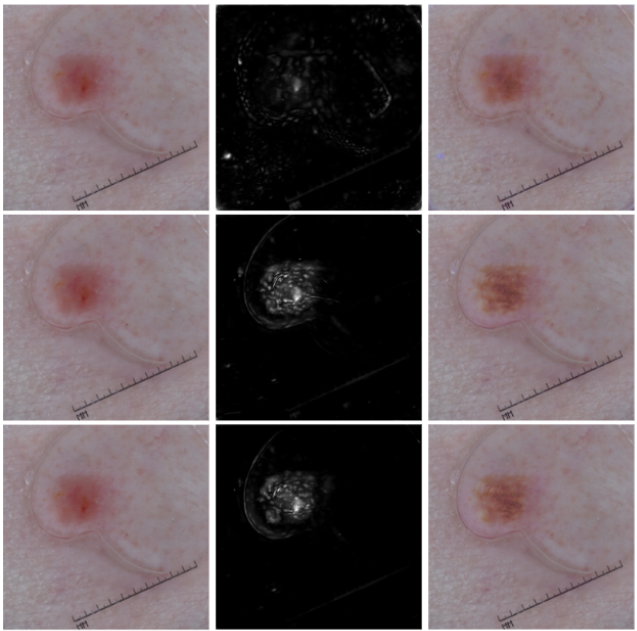}
        };

        \node[anchor=south, font=\bfseries] at ([xshift=-0.26\textwidth]img.north) {Original};
        \node[anchor=south, font=\bfseries] at (img.north) {Change Mask};
        \node[anchor=south, font=\bfseries] at ([xshift=0.26\textwidth]img.north) {Counterfactual};

        \node[anchor=east, font=\bfseries] at ([yshift=0.26\textwidth]img.west) {Global};
        \node[anchor=east, font=\bfseries] at (img.west) {Patch};
        \node[anchor=east, font=\bfseries] at ([yshift=-0.26\textwidth]img.west) {CLARA-CF};
    \end{tikzpicture}
    \caption{Qualitative ablation progression for a representative BCC$\rightarrow$MEL intervention. Patch isolates the introduction of local prediction evidence relative to Global, while CLARA-CF additionally incorporates spatial guidance and representation anchoring.}
    \label{fig:qualitative_ablation}
\end{figure*}

Figure~\ref{fig:qualitative_ablation} illustrates the progression of the method for a representative BCC$\rightarrow$MEL intervention. The Global configuration provides the image-level baseline, Patch isolates the effect of introducing local prediction evidence, and the complete CLARA-CF configuration additionally incorporates spatial guidance and representation anchoring.

\section{Additional Spatial Alignment Results}
\label{sec:supp_alignment}

Table~\ref{tab:supp_alignment} reports additional spatial alignment results for Cardiomegaly, Consolidation, and Edema. Generation was attempted on the original evaluation cohorts with available CheXlocalize annotations, consisting of 154 Cardiomegaly, 29 Consolidation, and 79 Edema test images, and spatial alignment metrics are computed over successful counterfactual interventions. As in the main paper, patch-level prediction provides the main improvement in geometric overlap, while spatial guidance increases the concentration of changes within the annotations when combined with patch-level prediction.

\begin{table}[H]
\centering
\caption{Additional chest radiography alignment results. CM: Cardiomegaly; CO: Consolidation; ED: Edema. Higher values indicate stronger correspondence with pathology annotations.}
\label{tab:supp_alignment}
\small
\setlength{\tabcolsep}{2.5pt}
\begin{tabular}{llcccc}
\toprule
Path. & Metric & Global & \makecell{Global\\+ G} & Patch & \makecell{CLARA-CF\\w/o anchor} \\
\midrule
\multirow{4}{*}{CM}
& IoU       & 0.187 & 0.190 & 0.371 & \textbf{0.380} \\
& Dice      & 0.309 & 0.312 & 0.537 & \textbf{0.547} \\
& Mass GT   & 0.216 & 0.269 & 0.423 & \textbf{0.516} \\
& Mass gain & 0.077 & 0.138 & 0.287 & \textbf{0.382} \\
\midrule
\multirow{4}{*}{CO}
& IoU       & 0.172 & 0.189 & 0.272 & \textbf{0.287} \\
& Dice      & 0.283 & 0.302 & 0.418 & \textbf{0.429} \\
& Mass GT   & 0.210 & 0.301 & 0.281 & \textbf{0.313} \\
& Mass gain & 0.115 & 0.200 & 0.190 & \textbf{0.225} \\
\midrule
\multirow{4}{*}{ED}
& IoU       & 0.142 & 0.156 & 0.229 & \textbf{0.247} \\
& Dice      & 0.248 & 0.269 & 0.372 & \textbf{0.396} \\
& Mass GT   & 0.173 & 0.218 & 0.238 & \textbf{0.274} \\
& Mass gain & 0.091 & 0.147 & 0.163 & \textbf{0.198} \\
\bottomrule
\end{tabular}
\end{table}

\section{Additional Qualitative Examples}
\label{sec:supp_qualitative}

The following examples provide additional qualitative results across the evaluated diagnostic, protected-attribute, and artifact interventions. Each case shows the original image, the corresponding counterfactual change mask, and the generated counterfactual. These examples complement the quantitative evaluation by illustrating the appearance and spatial distribution of the changes produced by CLARA-CF across intervention types and directions.

\newcommand{\suppQualTable}[5]{%
\begin{table*}[!t]
\centering
\caption{#1}
\label{#2}
\begingroup
\small
\setlength{\tabcolsep}{3pt}
\renewcommand{\arraystretch}{1.2}
\begin{tabular}{|>{\centering\arraybackslash}m{0.05\textwidth}|@{}c@{}|}
\hline
\textbf{Int.} &
\begin{tabular}{>{\centering\arraybackslash}m{0.89\textwidth}}
    \makebox[\dimexpr\linewidth/3\relax][c]{\textbf{Original}}%
    \makebox[\dimexpr\linewidth/3\relax][c]{\textbf{Mask}}%
    \makebox[\dimexpr\linewidth/3\relax][c]{\textbf{Counterfactual}}
\end{tabular} \\
\hline
\rotatebox[origin=c]{90}{\textbf{#3}} &
\begin{tabular}{>{\centering\arraybackslash}m{0.89\textwidth}}
    \vspace*{2.5pt}\includegraphics[width=\linewidth]{#4}\vspace*{2.5pt} \\
    \hline
    \vspace*{2.5pt}\includegraphics[width=\linewidth]{#5}\vspace*{2.5pt}
\end{tabular} \\
\hline
\end{tabular}
\endgroup
\end{table*}
}

\suppQualTable{Qualitative CLARA-CF Young$\rightarrow$Old intervention examples.}{tab:qualitative_young_to_old}{Young$\rightarrow$Old}{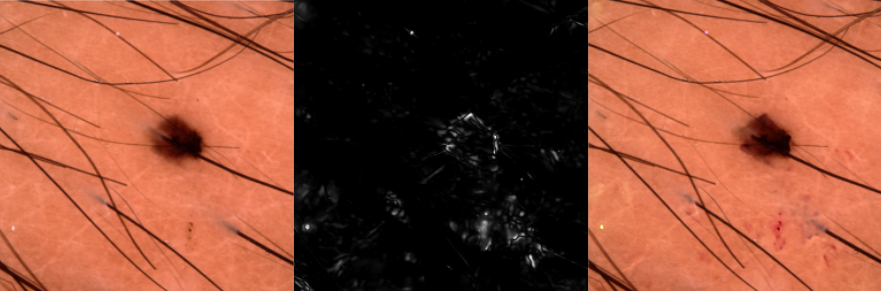}{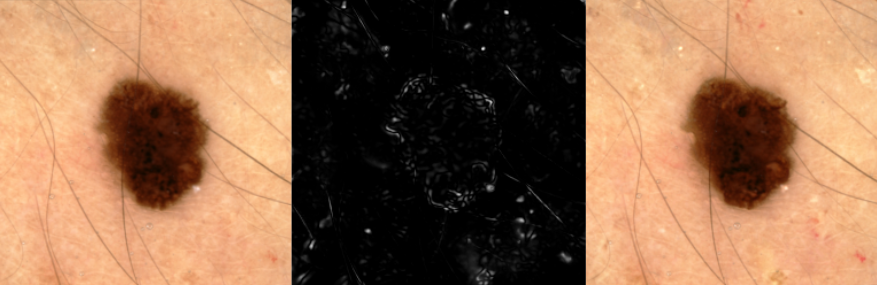}

\suppQualTable{Qualitative CLARA-CF Old$\rightarrow$Young intervention examples.}{tab:qualitative_old_to_young}{Old$\rightarrow$Young}{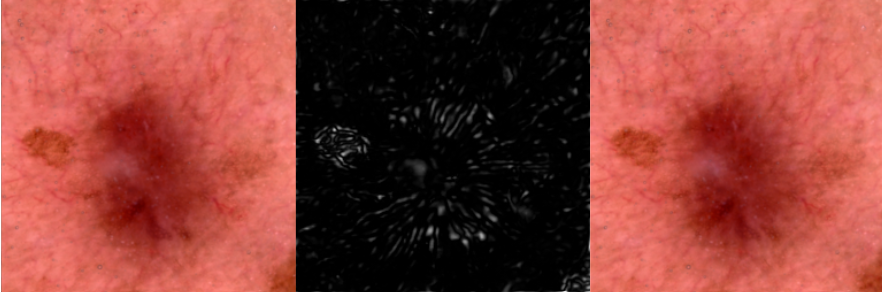}{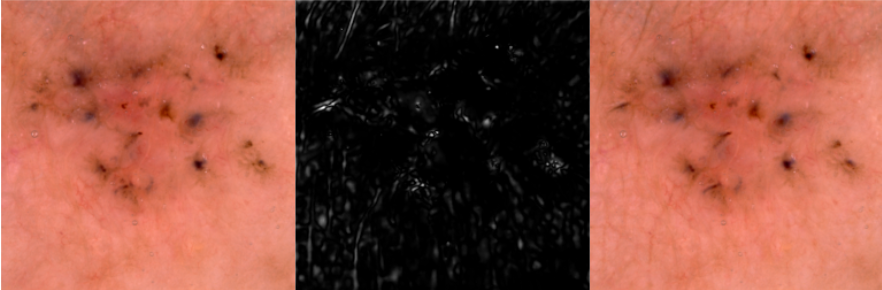}

\suppQualTable{Qualitative CLARA-CF Ruler$\rightarrow$No Ruler intervention examples.}{tab:qualitative_ruler_to_no_ruler}{Ruler$\rightarrow$No Ruler}{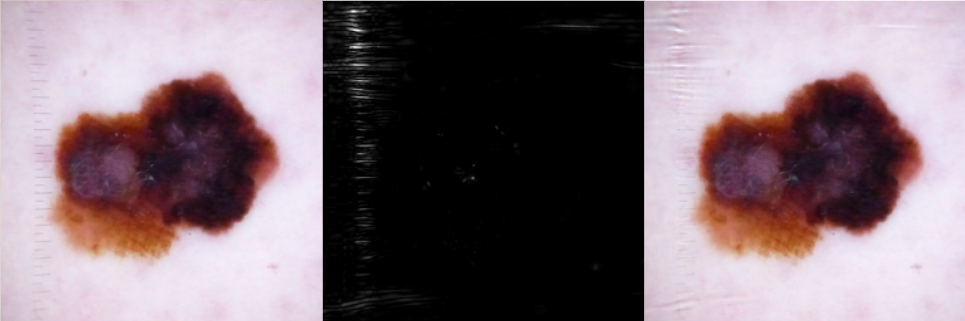}{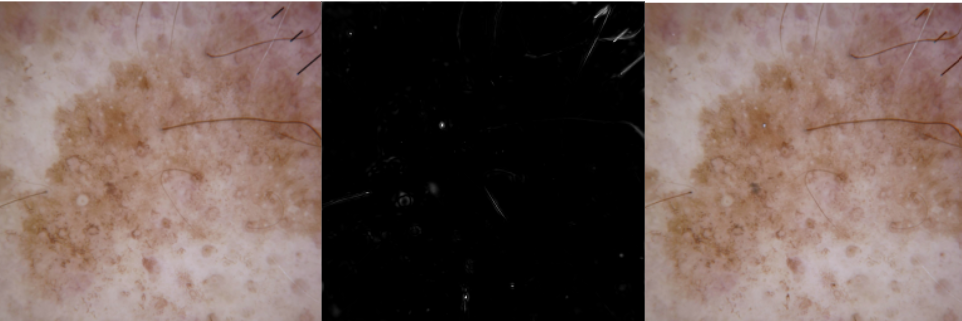}

\suppQualTable{Qualitative CLARA-CF No Ruler$\rightarrow$Ruler intervention examples.}{tab:qualitative_no_ruler_to_ruler}{No Ruler$\rightarrow$Ruler}{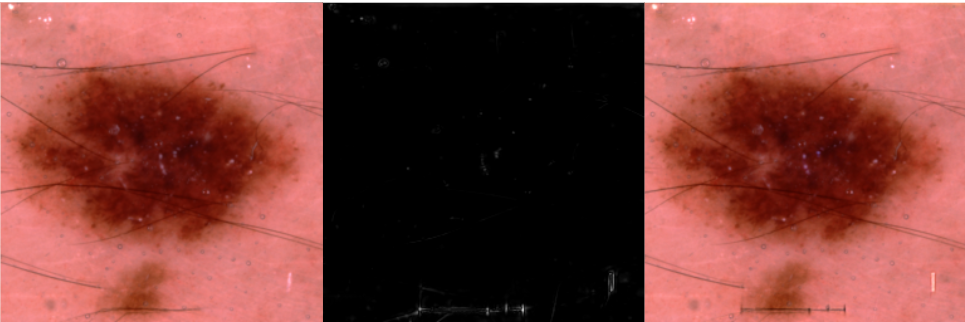}{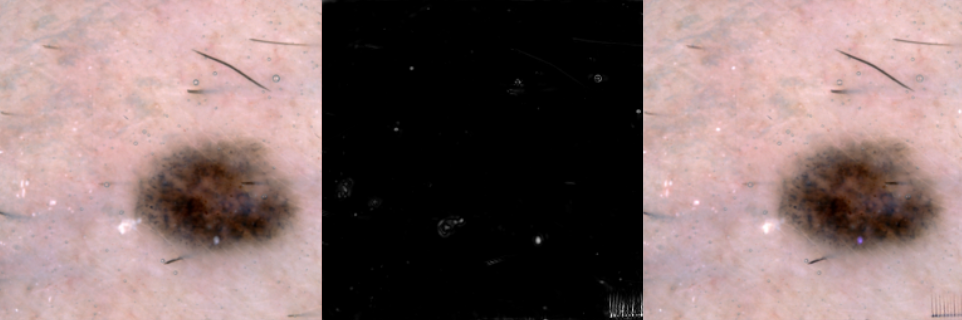}

\suppQualTable{Qualitative CLARA-CF NV$\rightarrow$MEL intervention examples.}{tab:qualitative_nv_to_mel}{NV$\rightarrow$MEL}{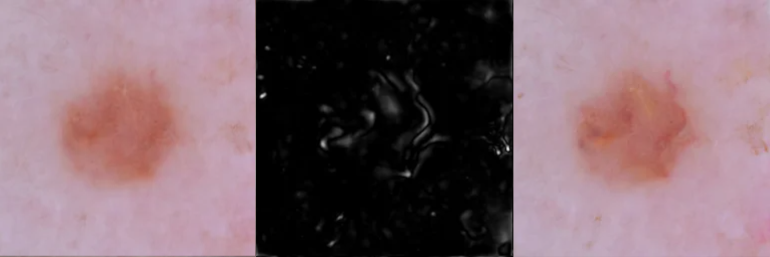}{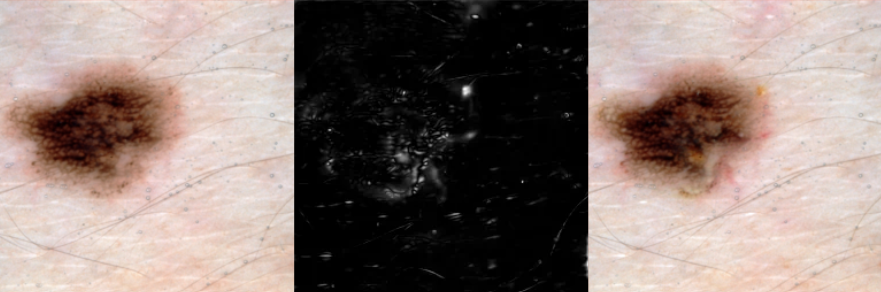}

\suppQualTable{Qualitative CLARA-CF MEL$\rightarrow$NV intervention examples.}{tab:qualitative_mel_to_nv}{MEL$\rightarrow$NV}{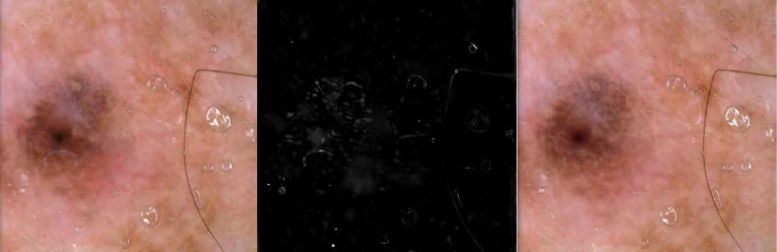}{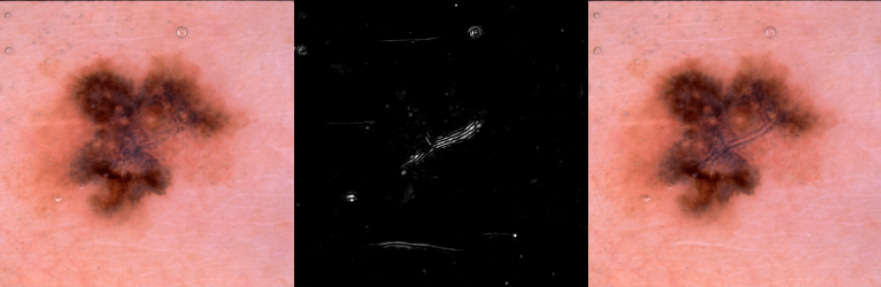}

\suppQualTable{Qualitative CLARA-CF BCC$\rightarrow$MEL intervention examples.}{tab:qualitative_bcc_to_mel}{BCC$\rightarrow$MEL}{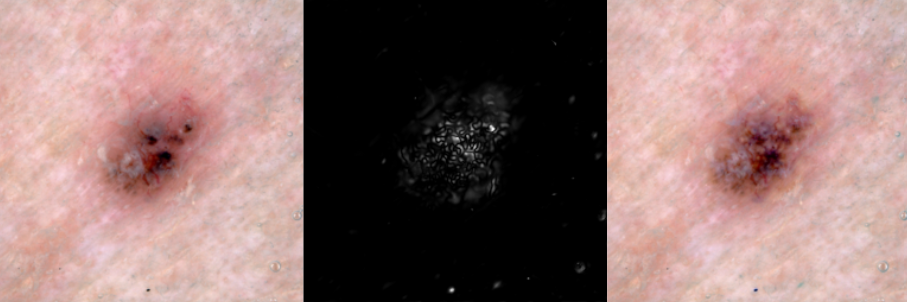}{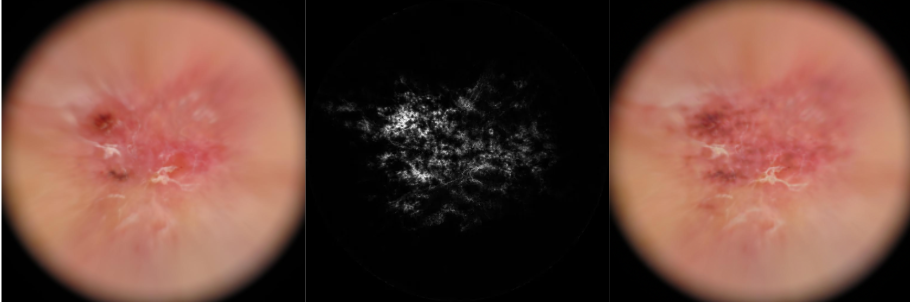}

\suppQualTable{Qualitative CLARA-CF MEL$\rightarrow$BCC intervention examples.}{tab:qualitative_mel_to_bcc}{MEL$\rightarrow$BCC}{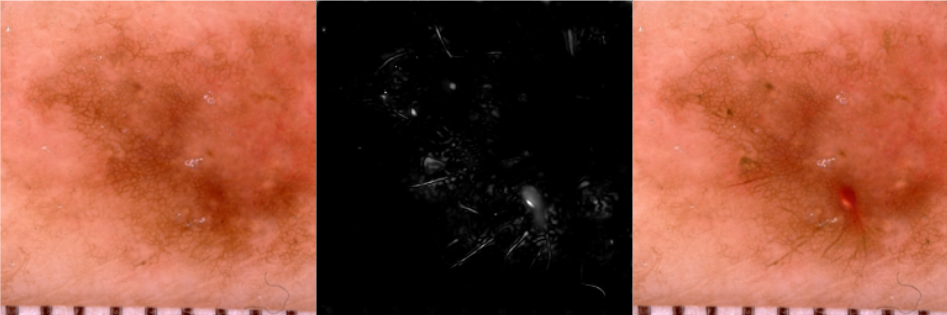}{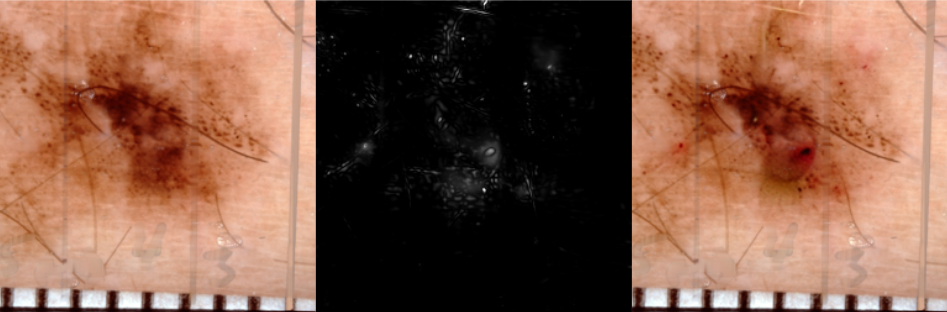}

\suppQualTable{Qualitative CLARA-CF Lung Opacity: Absent$\rightarrow$Present intervention examples.}{tab:qualitative_lo_absent_to_present}{Lung Opacity: Absent$\rightarrow$Present}{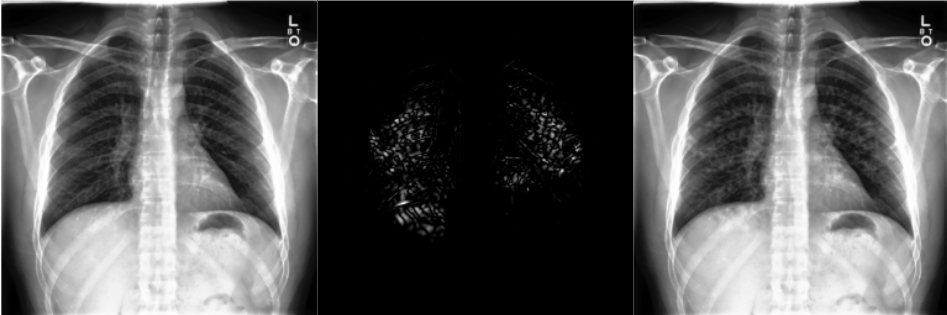}{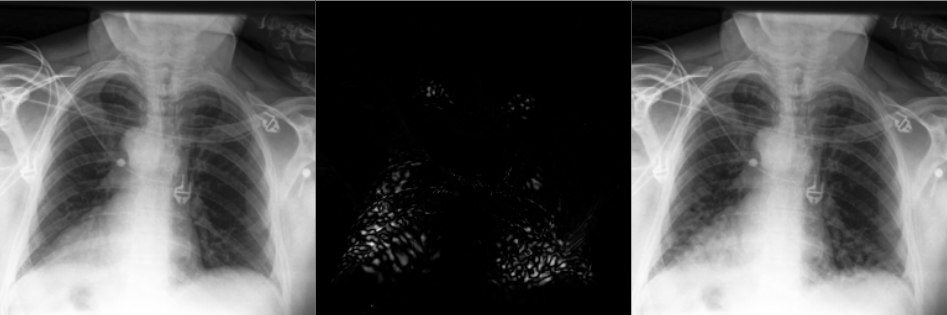}

\suppQualTable{Qualitative CLARA-CF Lung Opacity: Present$\rightarrow$Absent intervention examples.}{tab:qualitative_lo_present_to_absent}{Lung Opacity: Present$\rightarrow$Absent}{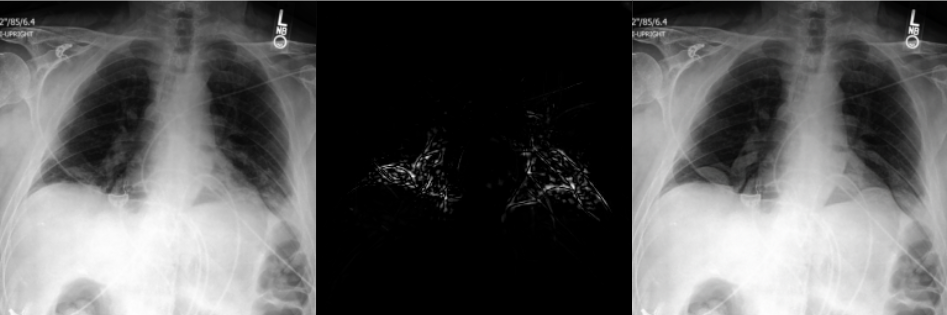}{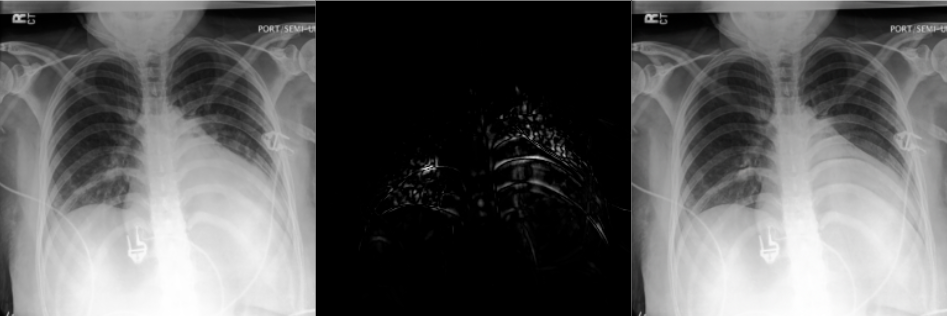}

\suppQualTable{Qualitative CLARA-CF Female$\rightarrow$Male intervention examples.}{tab:qualitative_female_to_male}{Female$\rightarrow$Male}{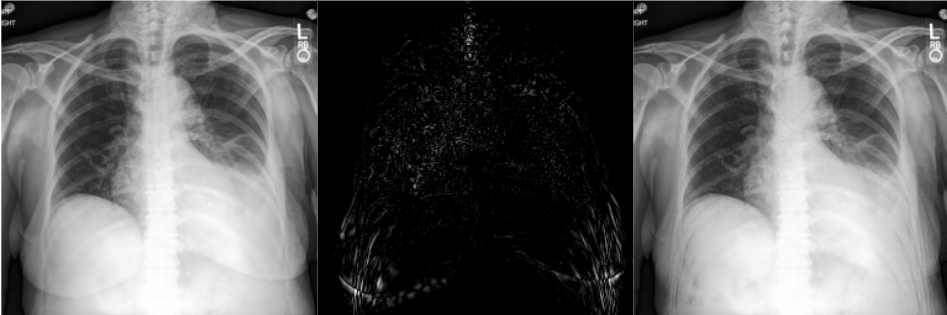}{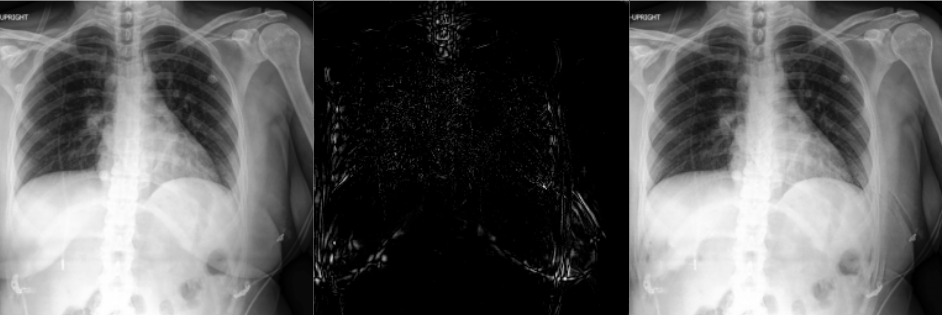}

\suppQualTable{Qualitative CLARA-CF Male$\rightarrow$Female intervention examples.}{tab:qualitative_male_to_female}{Male$\rightarrow$Female}{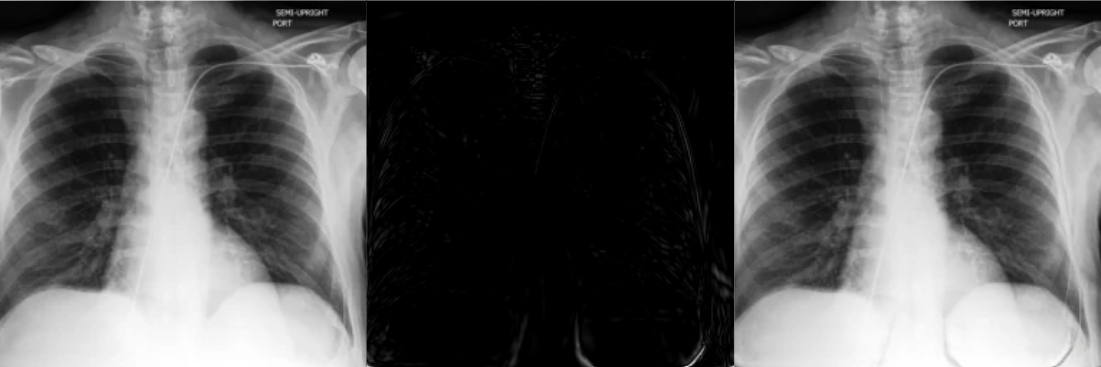}{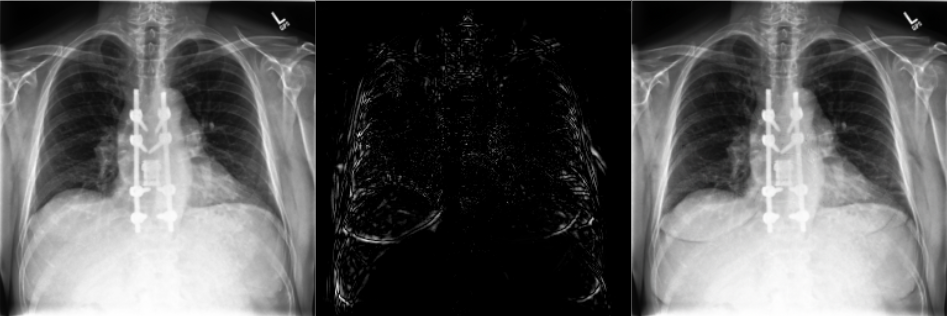}

\end{document}